\documentclass[10pt,letterpaper]{article}
\usepackage[letterpaper,textwidth=5.85in,top=1in,bottom=1in,footskip=30pt]{geometry}
\usepackage[T1]{fontenc}
\usepackage{times}
\usepackage{amsmath,amssymb}
\usepackage{graphicx,booktabs,multirow,float,placeins,microtype}
\usepackage[authoryear,round]{natbib}
\usepackage{xcolor}
\definecolor{ink}{HTML}{153045}
\definecolor{link}{HTML}{08596A}
\usepackage[colorlinks=true,citecolor=link,linkcolor=link,urlcolor=link]{hyperref}
\hypersetup{pdftitle={SynUrbanSAT: Controllable Satellite Data Synthesis for Urban Semantic 3D Reconstruction}}
\setcitestyle{authoryear,round,citesep={;},aysep={,},yysep={;}}
\makeatletter
\renewcommand{\section}{\@startsection{section}{1}{0pt}{-2.2ex plus -.4ex minus -.2ex}{.9ex}{\large\bfseries\color{ink}\raggedright}}
\renewcommand{\subsection}{\@startsection{subsection}{2}{0pt}{-1.8ex plus -.3ex minus -.2ex}{.65ex}{\fontsize{11}{13}\selectfont\bfseries\color{ink}\raggedright}}
\renewcommand{\subsubsection}{\@startsection{subsubsection}{3}{0pt}{-1.4ex plus -.2ex minus -.2ex}{.4ex}{\normalsize\bfseries\raggedright}}
\makeatother
\renewenvironment{abstract}{\par\medskip\centerline{\large\bfseries\color{ink}Abstract}\smallskip\par\noindent}{\par\medskip}
\newcommand{\method}{\textbf{SynUrbanSAT}}
\newcommand{\dataset}{\textbf{SynUrbanSAT-20}}

\begin{document}
\begingroup
\centering
{\color{ink}\fontsize{17.8}{21}\selectfont\bfseries
SynUrbanSAT: Controllable Satellite Data Synthesis\\
for Urban Semantic 3D Reconstruction\par}
\vspace{7pt}
\hypersetup{pdfauthor={Jun Jiang, Yixuan Ma, Weizhou Zhang, Jiahui Liu, Chirui Chang, Fengyang Ye, Donglin Yang, Xiaojuan Qi, Xuguang Wang}}
{\bfseries Jun Jiang$^{*}$\quad Yixuan Ma$^{*}$\quad Weizhou Zhang\quad Jiahui Liu\quad Chirui Chang\\[3pt]
Fengyang Ye\quad Donglin Yang\quad Xiaojuan Qi$^{\dagger}$\quad Xuguang Wang$^{\dagger}$\par}
The University of Hong Kong\par
{\small $^{*}$Equal contribution.\qquad $^{\dagger}$Corresponding authors.\par}

\vspace{4pt}
{\small\url{https://hkujasonjiang.github.io/work/SynUrbanSAT}\par}
\endgroup
\vspace{6pt}
\vspace{0pt}
\begingroup
\setlength{\intextsep}{3pt}
\begin{figure}[H]
  \centering
  \includegraphics[width=0.9\linewidth]{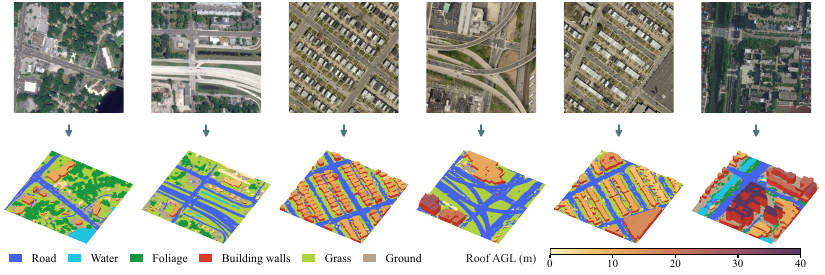}
  \caption{Showcases of urban semantic 3D reconstruction with monocular satellite imagery, enabled by \method{}, a controllable and scalable satellite data synthesis pipeline.}
  \label{fig:teaser}
\end{figure}
\endgroup

\begin{abstract}
Urban semantic 3D reconstruction from monocular satellite imagery, i.e., predicting per-pixel semantics and above-ground heights, requires geographically diverse data with aligned semantic and height supervision, yet acquiring precise annotations at scale remains costly. Existing synthesis methods struggle to jointly provide real-world urban layouts, realistic appearance, and spatially aligned supervision. To address this gap, we propose SynUrbanSAT, a scalable and controllable data-synthesis pipeline that combines OpenStreetMap (OSM)-based 3D scene construction with diffusion-based satellite image synthesis. A heterogeneous dual-condition adapter (HDCA) integrates categorical semantics and continuous metric heights to guide the generation of realistic satellite imagery. The pipeline supports controllable data augmentation by varying building-height distributions, vegetation configurations, viewpoints, and appearance. It enables scalable synthesis of geographically diverse data across cities with a single trained generator, while offering the option to train a dedicated generator on limited target-city imagery for local data augmentation. To support a broad range of downstream urban perception and reconstruction tasks, we construct SynUrbanSAT-20, comprising 20,097 samples across 20 cities with synthetic RGB images and aligned semantic labels, height maps, polygon maps, point clouds, and 3D meshes. Experiments demonstrate that our image generation method improves visual fidelity and the utility of synthetic data for downstream learning. Specifically, the generated images closely follow input conditions, surpassing open-source models and matching a commercial model in semantic adherence while achieving the most accurate height control via HDCA. Furthermore, the complete pipeline outperforms existing synthetic training sources in urban semantic 3D reconstruction.

\end{abstract}

\clearpage
\section{Introduction}
\label{sec:introduction}

In remote sensing, urban semantic 3D reconstruction from monocular satellite imagery, which assigns a semantic class and an above-ground height to every pixel~\citep{kunwar2021dfc}, requires both urban semantics and above-ground geometry, supporting applications such as city-scale physics simulations~\citep{tominaga2008aij}, urban planning~\citep{biljecki2015applications}, and autonomous driving~\citep{dosovitskiy2017carla}.%
However, overhead satellite imagery provides limited height cues, particularly in near-nadir views, while variations in acquisition conditions further complicate height estimation~\citep{weir2019spacenet}.
Besides, robust urban understanding across regions is challenged due to substantial geographic variation in urban layouts, architectural styles, vegetation types, and ground surface appearances~\citep{wang2021loveda,xia2023openearthmap}. 
Therefore, learning to recover semantic and geometric information requires large-scale, geographically diverse training data with spatially aligned RGB imagery and supervision~\citep{cong2022satmae}.

Although satellite imagery is abundant, acquiring precise semantic and height supervision at scale remains costly, requiring labor-intensive annotation and airborne LiDAR surveys~\citep{xiong2023the,toker2024satsynth}. Measurement errors and misalignment between RGB imagery and height maps further compromise supervision quality~\citep{xiong2023gamus,bosch2019semantic,rottensteiner2014results}. Existing datasets also cover limited regions and provide different subsets of semantic and geometric supervision~\citep{bosch2019semantic,xiong2023gamus,wang2021loveda,weir2019spacenet,isprs2dsemantic}. Public map data such as OpenStreetMap (OSM) can reduce acquisition costs, but their annotations may be incomplete, inaccurate, or misaligned with satellite imagery~\citep{haklay2008osm,haklay2010quality}. These limitations motivate synthetic data generation as a scalable alternative.

Existing synthetic approaches provide scalable, aligned supervision and broadly follow two paradigms: rendering-based approaches and diffusion-based approaches.
Rendering-based approaches procedurally construct 3D urban scenes in modeling software, then jointly render aligned RGB images, semantic annotations, and height maps \citep{song2024synrs3d}. While ensuring precise supervision, procedural generation rules and conventional rendering limit geographic fidelity and visual realism.
In contrast, diffusion-based approaches generate paired RGB images and semantic annotations~\citep{toker2024satsynth}  or translate real-world layouts and semantic annotations into realistic satellite images~\citep{sastry2024geosynth}. Further, task-specific RGB references and feedback can improve controllability and transferability \citep{dong2026tisynth,yang2026todsynth}. However, these approaches primarily focus on 2D semantic supervision and typically lack height maps aligned with the generated imagery~\citep{toker2024satsynth,dong2026tisynth,yang2026todsynth}.
This motivates us to explore: can we synthesize realistic satellite imagery grounded in real-world urban layouts while retaining explicit control over 3D geometry and consistency with aligned supervision?

We introduce \method{}, a controllable data-synthesis pipeline that converts OSM urban layouts into synthetic satellite RGB images with aligned semantic annotations and metric-height maps for urban semantic 3D reconstruction. It combines precise supervision from 3D scene rendering with diffusion-based realistic RGB synthesis conditioned on semantic and height maps. The pipeline can generate large-scale remote sensing datasets by varying urban layouts, building-height distributions, vegetation configurations, and viewpoints. It can further be extended to support data augmentation by varying generation prompts, and finer-grained semantic understanding by adding new object categories.
Building on this pipeline, we construct \dataset{}, comprising 20,097 samples across 20 diverse cities. Beyond synthetic RGB images, semantic annotations, and metric height maps, the dataset provides aligned polygon maps, point clouds, and 3D meshes. These complementary types of supervision can support a broader range of downstream tasks. Experiments show that our synthesized imagery outperforms open-source generative models and rivals a commercial model in semantic adherence, while delivering the most precise height control among all evaluated baselines. Moreover, it improves downstream learning over rendered imagery, and the full pipeline surpasses existing synthetic sources in urban semantic 3D reconstruction. Our contributions are:

\begin{itemize}
\item We introduce \method{}, a controllable remote sensing data synthesis pipeline that converts real-world urban layouts and configurable 3D scenes into satellite imagery conditioned on semantic and geometric annotations. By varying building-height distributions, vegetation configurations, viewpoints, and generation prompts, this pipeline also enables scalable and controllable construction of diverse, richly annotated datasets.
\item We develop \textbf{HDCA}, a heterogeneous dual-condition adapter that fuses categorical semantics and continuous metric heights into ControlNet-compatible features for satellite image synthesis. Extensive ablations show that HDCA delivers the strongest height consistency, accurately localizes building-height edits, and yields the best downstream height estimation performance.
\item We construct \dataset{}, comprising 20,097 samples across 20 cities with synthetic RGB images, aligned semantic and height annotations, polygon maps, point clouds, and 3D meshes to support diverse urban perception and reconstruction tasks.
\end{itemize}

\section{Related Work}
\label{sec:related}

\textbf{Real-world datasets.}
Learning urban semantics and geometry requires geographically diverse imagery with aligned annotations, yet existing datasets address different aspects of this requirement. LoveDA provides a 2D segmentation benchmark capturing urban--rural variation across three Chinese cities~\citep{wang2021loveda}, while OpenEarthMap provides land-cover annotations worldwide~\citep{xia2023openearthmap} and SpaceNet 2 offers building footprints across four cities~\citep{vanetten2018spacenet}. Their annotations primarily support land-cover understanding and building extraction, leaving geometric supervision to other resources. US3D provides semantic labels, elevation, and point clouds for two U.S. cities~\citep{bosch2019semantic}, while GAMUS pairs RGB imagery with nDSM and semantic annotations across five U.S. cities~\citep{xiong2023gamus}. ISPRS Potsdam and Vaihingen benchmarks provide semantic and height information for two German cities~\citep{isprs2dsemantic}. However, scaling such supervision to larger urban areas and new cities remains costly. %

\textbf{Rendering-based synthesis.}
Rendering-based approaches address the annotation bottleneck by deriving supervision from explicit 3D scenes \citep{khose2024skyscenes,alaaeldin2026topair}. Procedural modeling enables systematic variation in urban layouts and scene assets \citep{kong2020synthinel}. SyntheWorld combines this approach with diffusion-generated textures for land-cover mapping and building change detection \citep{song2024syntheworld}, while SynRS3D additionally provides precise height supervision for semantic 3D understanding \citep{song2024synrs3d}. Other approaches expand the sources and forms of geometric data \citep{chen2022stpls3d,li2023matrixcity}. THE obtains height supervision from game environments \citep{xiong2023the}, SMARS simulates photogrammetric acquisition to produce orthophotos and DSMs \citep{fuentesreyes2023smars}, and UrbanScene3D provides real and synthetic scenes for multi-view reconstruction \citep{lin2022urbanscene3d}. To better reflect real-world urban layouts, geotypical synthesis further incorporates OSM-derived street layouts \citep{song2025geotypical}. Although these approaches improve scene diversity and supervision availability, rule-based layouts may not fully capture the spatial layouts of real cities, while rendered appearance remains constrained by available assets, materials, and rendering pipelines. Together, these structural and visual gaps limit the fidelity of synthetic imagery to real-world scenarios.

\textbf{Diffusion-based synthesis.}
Diffusion models offer a complementary way to improve visual realism \citep{ho2020ddpm,rombach2022ldm,khanna2024diffusionsat}. For controlled generation, SatSynth jointly synthesizes image--mask pairs \citep{toker2024satsynth}, while EarthSynth introduces category control and data selection for multiple remote sensing tasks \citep{pan2025earthsynth}. Beyond semantic layouts, CRS-Diff combines text, metadata, and image-derived conditions to broaden generation control \citep{tang2024crsdiff}. To strengthen downstream utility, TISynth incorporates reference imagery for appearance transfer \citep{dong2026tisynth}, and TODSynth guides sampling with segmentation feedback \citep{yang2026todsynth}. Geographic grounding provides another direction: GeoSynth combines map-based layouts with location context \citep{sastry2024geosynth}, while OSMGen and VectorSynth exploit vector geometry and semantic attributes for finer spatial control \citep{ziashahabi2025osmgen,cher2026vectorsynth}. These advances improve visual realism and spatial control, but scaling diffusion-based synthesis to diverse cities with aligned 3D supervision remains challenging. To address this gap, \method{} draws on the complementary strengths of rendering-based and diffusion-based approaches to synthesize satellite RGB images from OSM urban layouts. This enables large-scale synthesis across real-world urban layouts, combining high-fidelity appearance with spatially aligned supervision.

\clearpage
\section{Methodology}
\label{sec:method}

\subsection{Overview}
\label{sec:method_overview}

\begin{figure}[!t]
  \centering
  \includegraphics[width=\linewidth]{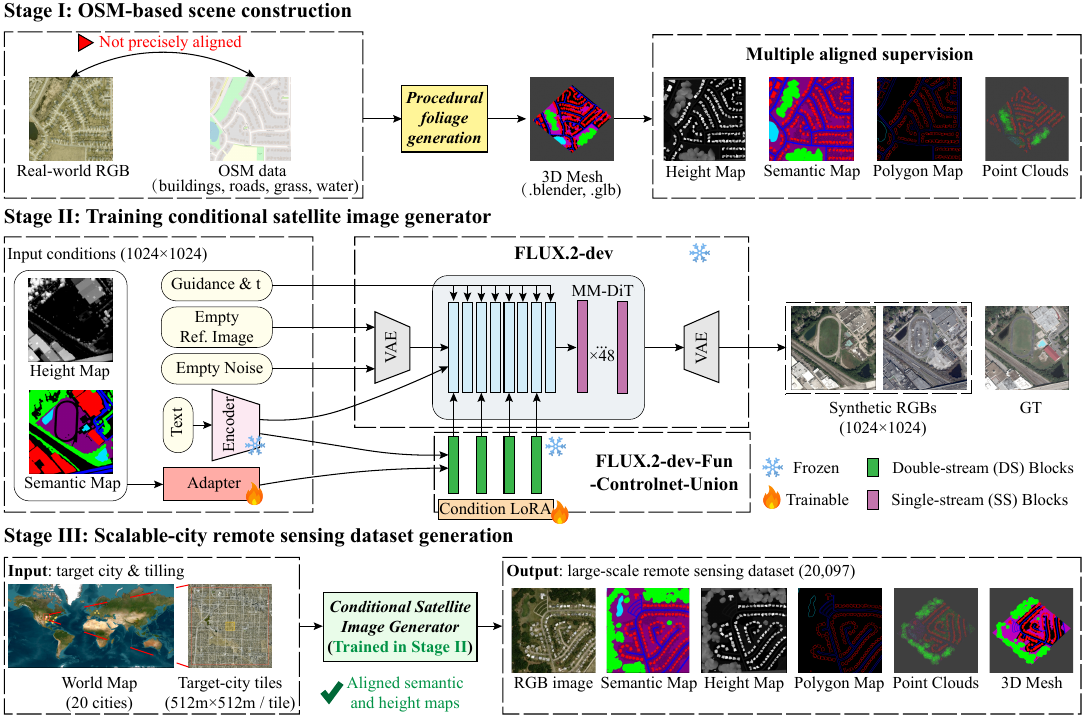}
  \caption{Overview of \method, a controllable satellite imagery synthesis pipeline that comprises three stages: (1) Generate real-world urban layout and aligned supervision based on OSM data; (2) Train a realistic satellite image generator conditioned on semantic and height maps; (3) Generate the large-scale synthetic remote sensing dataset, \dataset{}, with real-world layouts and high-fidelity visual appearance, comprising 20,097 tiles from 20 diverse cities.}
  \label{fig:overview}
\end{figure}

We develop a controllable urban satellite imagery synthesis pipeline, \method{}, comprising three stages. As illustrated in Figure~\ref{fig:overview}, we first construct 3D urban scenes from OSM data through procedural modeling in Blender, deriving semantic annotations, height and polygon maps, point clouds, and 3D meshes. Second, we train a diffusion-based generator jointly conditioned on semantic and metric-height maps to synthesize realistic satellite RGB imagery. Finally, we apply the trained generator to synthesize satellite imagery, producing a large-scale dataset with real-world urban layouts, realistic appearance, and spatially aligned supervision.

\subsection{Stage 1: OSM-based 3D scene construction}
\label{sec:osm_layout}

\textbf{Real-world urban layouts.} As an open collaborative platform, OSM~\citep{haklay2008osm} provides global data on building footprints, roads, water bodies, vegetation, and land cover. However, irregular collection and updating limit the use of OSM annotations as direct supervision. Nevertheless, OSM captures diverse real-world urban layouts, which we use to construct 3D scenes and generate spatially aligned supervision.

\begin{figure}[!htbp]
  \centering
  \includegraphics[width=\linewidth]{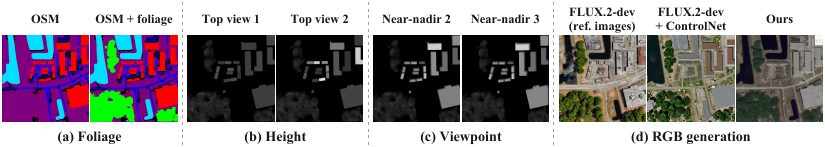}
  \caption{OSM scene controls and RGB synthesis. (a) Procedural foliage generation. (b) Building-height variations. (c) Viewpoints: $15^\circ$/$135^\circ$ and $25^\circ$/$225^\circ$ (tilt/azimuth). (d) FLUX.2-dev with reference images, FunCN, and ours with fixed inputs.}
  \label{fig:osm_variations}
\end{figure}

\textbf{3D scene construction.} We first construct 3D urban scenes from OSM vectors in Blender using BlenderGIS and procedural modeling, preserving the mapped geometry of buildings, roads, water bodies, and land surfaces. We then assign building heights using valid OSM height or floor-count attributes when available; otherwise, we sample heights from predefined distributions (e.g., Gaussian or long-tailed), as OSM building-height attributes are often missing or uniform. Finally, to supplement limited vegetation information in public datasets, we procedurally generate trees in open areas with controlled density, size, and placement (Figure~\ref{fig:osm_variations}(a)). Moreover, this procedural approach allows the same urban layout to be instantiated with different height distributions for buildings and different configurations of trees, enabling controllable data augmentation (Figure~\ref{fig:osm_variations}(b)).

\textbf{Multi-view rendering.} Height estimation from overhead imagery is challenging because near-orthographic views provide limited geometric cues~\citep{mou2018im2height}. To represent different viewing geometries, we render each constructed 3D scene from multiple viewpoints by varying camera tilt and azimuth, as illustrated in Figure~\ref{fig:osm_variations}(c). Each viewpoint yields a spatially aligned pair of semantic annotations and height maps. The 3D mesh, sampled point cloud, and nadir-view polygon map are shared across all views of the same scene.

\subsection{Stage 2: Conditioned Satellite Imagery Generator}
\label{sec:generator}

\begin{figure}[!htbp]
  \centering
  \includegraphics[width=0.9\linewidth]{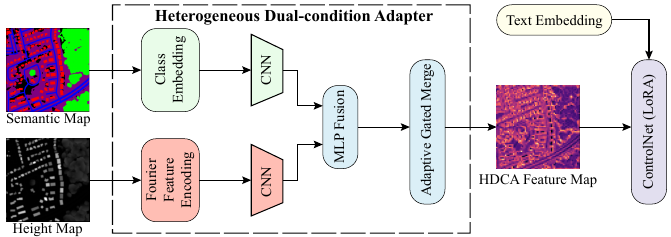}
  \caption{The architecture of HDCA, fusing categorical semantic labels and continuous heights.}
  \label{fig:hdca}
\end{figure}

\textbf{Architecture.}
We build the generator on pretrained FLUX.2-dev~\citep{bfl2025flux2} and FLUX.2-dev-Fun-Controlnet-Union (FunCN)~\citep{alibabapaiFuncn}. To adapt FunCN from natural images to overhead satellite imagery, we introduce a \emph{heterogeneous dual-condition adapter} (HDCA) and apply parameter-efficient LoRA~\citep{hu2022lora} updates (Figure~\ref{fig:overview}). As shown in Figure~\ref{fig:hdca}, HDCA uses separate encoding branches to accommodate categorical semantic labels and continuous heights: the semantic branch combines learned class embeddings with boundary-enhanced convolutions, while the height branch uses Fourier features~\citep{tancik2020fourier}. The resulting features are fused, projected, and downsampled to match FunCN's latent space. Then, FunCN processes these features and injects the resulting residuals into FLUX.2-dev's double-stream layers $0$, $2$, $4$, and $6$. Only HDCA and the LoRA parameters on FunCN are optimized, while the pretrained FLUX.2-dev and FunCN weights remain frozen.

\textbf{Training dataset.}
To adapt the generator to real-world satellite imagery, we select $125$ spatially non-overlapping RGB--semantic--height triplets of size $2048\times2048$ from US3D~\citep{bosch2019semantic}. We manually relabel the semantic annotations to correct original annotation errors and divide each triplet into four $1024\times1024$ crops to match the generator's input resolution, yielding \textbf{US3D-Enhanced} with $500$ aligned samples. These are split by source group into $400/48/52$ training/validation/test samples.

\textbf{Training configuration.}
The generator is trained at $1024\times1024$ resolution with a weighted MSE loss on predicted flow velocities. We use a fixed satellite prompt and a guidance scale of $3.5$, without data augmentation. AdamW is used with learning rates of $10^{-3}$ for HDCA and $10^{-4}$ for LoRA, weight decay of $0.01$, and gradient clipping at $1.0$. Learning rates are linearly warmed up over $400$ updates from $1\%$ of their base values, followed by cosine decay to $10^{-7}$. Training runs for $300$ epochs, with the selected checkpoint based on validation loss and qualitative inspection of generated images.

\subsection{Stage 3: Satellite Imagery Synthesis Pipeline}
\label{sec:dataset_pipeline}

\textbf{Synthesis settings.}
Our pipeline supports two synthesis settings. For cross-city synthesis, a generator is trained once and applied to urban layouts from other cities to construct geographically diverse data. For city-specific synthesis, a separate generator can be trained on a small amount of real imagery from a target city to synthesize satellite images that match its local appearance. Both settings enable scalable and cost-effective augmentation of real-world datasets.

\begin{figure}[!htb]
  \centering
  \includegraphics[width=1\linewidth]{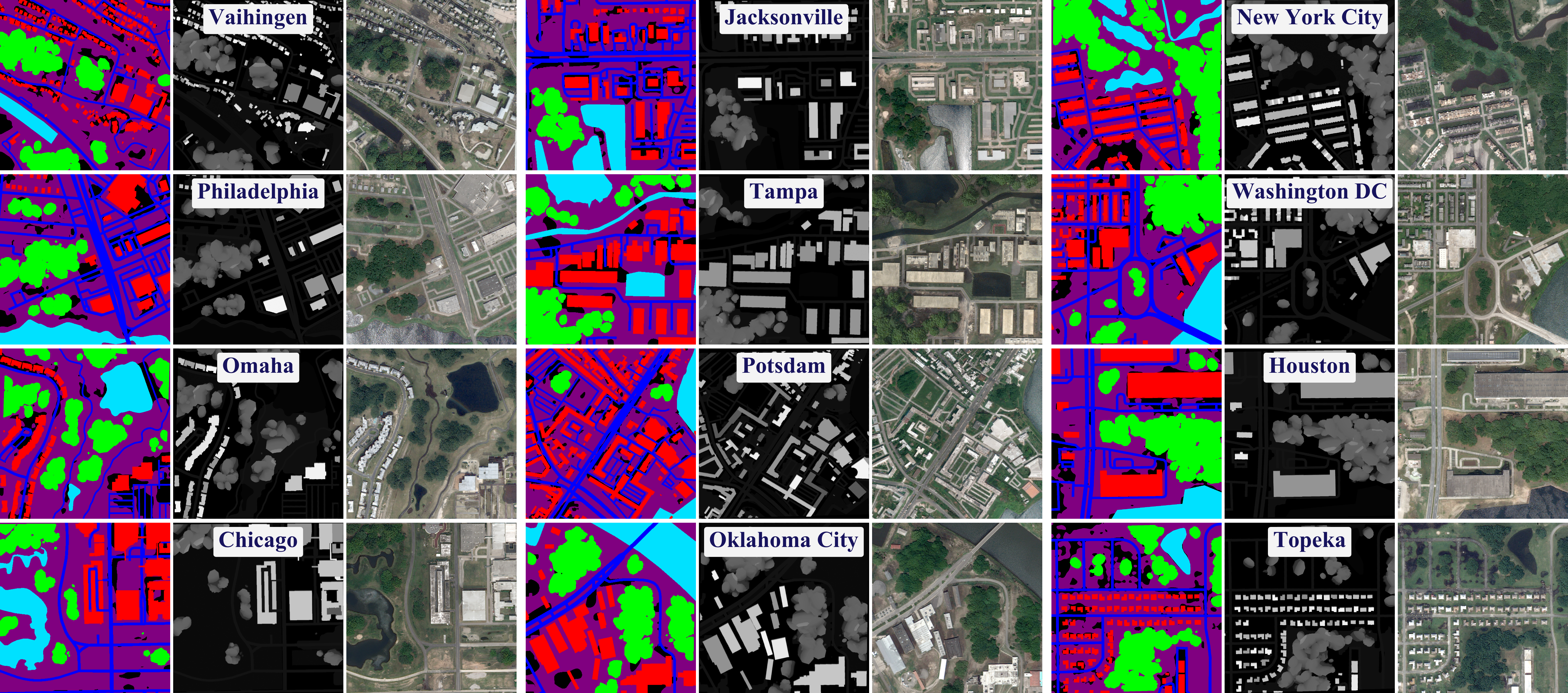}
  \caption{Samples (semantic annotations, height maps, synthetic RGBs) from \dataset{}.}
  \label{fig:cross_city_grid}
\end{figure}

\begin{figure}[!htb]
  \centering
  \includegraphics[width=\linewidth]{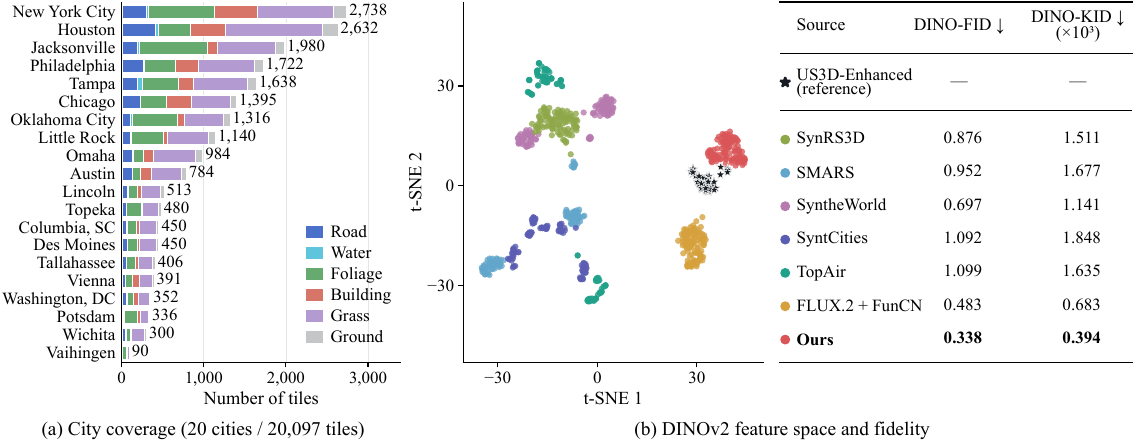}
  \caption{Dataset coverage and fidelity. (a) City tile counts and semantic class distribution. (b) Joint DINOv2 t-SNE and DINO-FID/DINO-KID ($\downarrow$), DINO-KID is scaled by $10^3$.}
  \label{fig:dataset_overview}
\end{figure}

\textbf{\dataset{} dataset.}
Following the cross-city synthesis setting, we use the generator trained on US3D-Enhanced to construct \dataset{}, comprising $20{,}097$ tiles from $20$ cities. Each tile pairs generated RGB imagery with aligned semantic annotations, height and polygon maps, point clouds, and 3D meshes. Figure~\ref{fig:cross_city_grid} shows representative samples, while Figure~\ref{fig:dataset_overview}(a) summarizes city coverage and class distribution. In addition, samples from \dataset{} achieve the lowest DINO-FID/DINO-KID among other synthetic sources relative to US3D-Enhanced, indicating higher visual fidelity (Figure~\ref{fig:dataset_overview}(b)).

\begin{figure}[!htb]
  \centering
  \includegraphics[width=\linewidth]{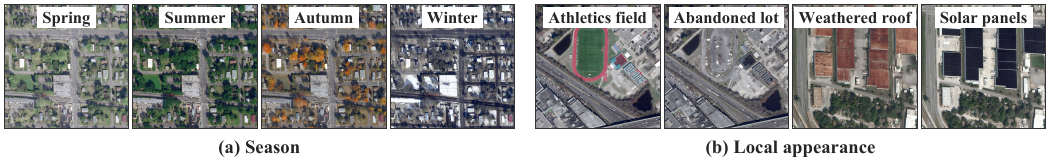}
  \caption{Prompt-controlled appearance. (a) Seasonal appearance variations. (b) Local appearance variations: athletics field/abandoned lot (left) and weathered/solar roofs (right).}
  \label{fig:prompt_control}
\end{figure}

\textbf{Extended controllability.}
Beyond these synthesis settings, our pipeline supports data augmentation to capture appearance variation across acquisition time and conditions. By varying text prompts, for example, it generates imagery with different seasonal characteristics and local appearances (Figure~\ref{fig:prompt_control}).

\section{Experiments}
\label{sec:experiments}\label{sec:results}

\subsection{Experimental Objectives and Setup}
\label{sec:experimental_setup}
To distinguish the contribution of RGB generation from the overall effectiveness of the pipeline, we evaluate both the RGB generation stage and the complete synthesis pipeline. Section~\ref{sec:synthetic_quality} compares our RGB generation method with other synthesis approaches in terms of generation quality, label adherence, and downstream semantic segmentation and height estimation. Section~\ref{sec:urban_semantic_3d_reconstruction} compares the complete pipeline with other synthetic training sources for urban semantic 3D reconstruction, and Section~\ref{sec:d17_ablation} ablates generator adaptation and the conditioning module. For downstream evaluation, separate DINOv2 (ViT-L/14) models with DPT decoders predict semantic labels and heights, evaluated using mIoU and RMSE, respectively.

\subsection{Generation Quality and Downstream Utility}
\label{sec:synthetic_quality}

\textbf{Label adherence and height control.} We first evaluate how closely the synthesized images adhere to their input conditions using an evaluator trained exclusively on real imagery to predict semantics and heights from each generated sample. Table~\ref{tab:generation_methods} compares our approach with unified multimodal models OmniGen2~\citep{wu2025omnigen2} and BAGEL~\citep{deng2025bagel}, the OSM-conditioned remote sensing generator GeoSynth~\citep{sastry2024geosynth}, and GPT-Image-2. While GPT-Image-2 achieves higher building IoU and boundary F-score, our generator attains the highest overall mIoU and lowest height RMSE, closely approaching the real-image reference, and most accurately follows height-edit directions.

\begin{table}[!htb]
\begingroup
\caption{Comparison with generation methods. Left: label adherence. Right: height-edit direction ($0.5\times\rightarrow1.5\times$). Input: S, semantic map; H, height map; (+H), right panel only. Bold: best generator. N/A: not applicable.}
\label{tab:generation_methods}
\begin{center}
\small\setlength{\tabcolsep}{2pt}
\begin{tabular*}{\linewidth}{@{\extracolsep{\fill}}llrrrrr@{}}
\toprule
\cmidrule(lr){3-6}\cmidrule(l){7-7}
Images & Input & \multicolumn{1}{c}{\shortstack{mIoU\\(\%) $\uparrow$}} & \multicolumn{1}{c}{\shortstack{Building\\IoU (\%) $\uparrow$}} & \multicolumn{1}{c}{\shortstack{Building\\BF@2px (\%) $\uparrow$}} & \multicolumn{1}{c}{\shortstack{Height\\RMSE (m) $\downarrow$}} & \multicolumn{1}{c}{\shortstack{Edit\\direction (\%) $\uparrow$}}\\
\midrule
Real RGB (reference) & -- & 71.12 & 79.18 & 78.87 & 2.93 & N/A\\
\midrule
OmniGen2 & S (+H) & 16.12 & 12.44 & 12.02 & 6.42 & 45.4\\
BAGEL & S (+H) & 21.99 & 27.62 & 34.23 & 6.85 & 40.4\\
GeoSynth & OSM map & 22.97 & 55.67 & 44.58 & 4.46 & N/A\\
GPT-Image-2 & S+H & 59.82 & \textbf{79.83} & \textbf{75.04} & 4.44 & 59.7\\
SynUrbanSAT (ours) & S+H & \textbf{70.07} & 75.75 & 74.39 & \textbf{2.86} & \textbf{81.6}\\
\bottomrule
\end{tabular*}
\end{center}
\endgroup
\end{table}

\begin{figure*}[!htbp]
  \centering
  \includegraphics[width=\linewidth]{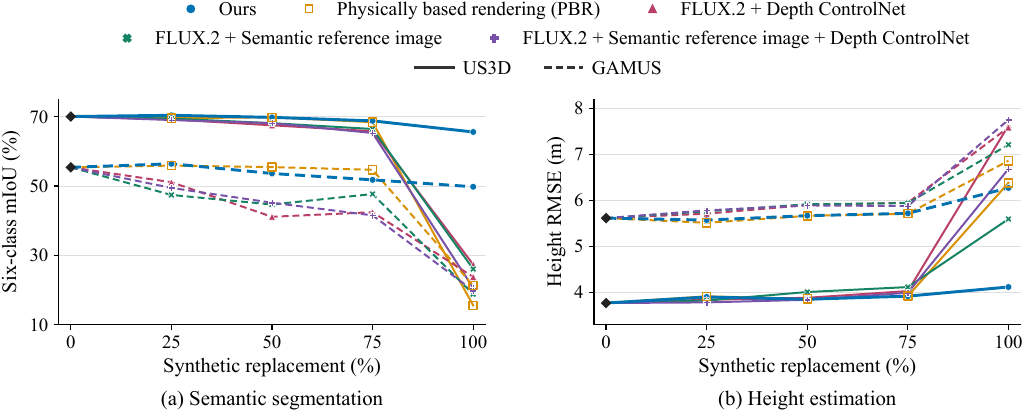}
  \caption{Downstream performance across synthetic replacement ratios on US3D (in-domain) and GAMUS (out-of-domain): (a) Semantic segmentation mIoU; (b) Height estimation RMSE.}
  \label{fig:replacement-curves}
\end{figure*}

\textbf{Comparison with Blender rendering and Flux.2 generations.}
We hold US3D-Enhanced layouts and supervision fixed and progressively replace real-world RGB with synthetic images across 400 training samples. As shown in Figure~\ref{fig:replacement-curves}, our generated RGB maintains comparatively stable downstream performance on test data from US3D (in-domain) and GAMUS (out-of-domain) as the replacement ratio increases, with gradual changes in segmentation mIoU and height RMSE. In contrast, the PBR (physically based rendering) baseline, which uses RGB images rendered directly in Blender, and the FLUX.2-based baselines exhibit pronounced degradation when real training imagery is fully replaced. These results suggest that our realistic RGB synthesis helps narrow the sim-to-real gap, preserving the utility of synthetic data for downstream tasks on real-world scenarios.

\begin{figure}[!htbp]
\centering
\includegraphics[width=\linewidth]{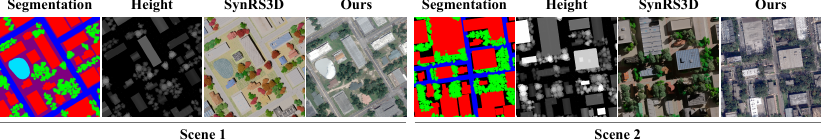}
\caption{Comparison on two SynRS3D scenes with shared semantic and height conditions.}
\label{fig:synrs3d_matched_generation}
\end{figure}

\textbf{Comparison with diffusion-based texturing.}
To compare our full-image generation with diffusion-based texturing, we use SynRS3D~\citep{song2024synrs3d}, whose ground sampling distance (GSD), semantic categories, and class distribution are comparable to those of our data. We use the semantic annotations and height maps from 400 SynRS3D layouts both to condition our RGB generator and as labels for downstream training. With layouts, labels, and training settings held fixed, we vary only the RGB source, as illustrated in Figure~\ref{fig:synrs3d_matched_generation}. The results of downstream performance are shown in Table~\ref{tab:d17_rgb}. Our generated RGB improves semantic segmentation on four of five datasets and reduces height estimation RMSE on US3D and GAMUS. These results support the advantage of our full-image generation over diffusion-based texturing.

\begin{table}[!htb]
\caption{Downstream performance when training on rendered versus generated RGB images with fixed SynRS3D layouts and labels. RBW stands for road, building, and water. Bold: best.}
\label{tab:d17_rgb}
\begin{center}
\small\setlength{\tabcolsep}{2pt}
\begin{tabular*}{\linewidth}{@{\extracolsep{\fill}}lrrrrrrr@{}}
\toprule
 & \multicolumn{2}{c}{US3D} & \multicolumn{2}{c}{GAMUS} & \multicolumn{1}{c}{LoveDA} & \multicolumn{1}{c}{Potsdam} & \multicolumn{1}{c}{SpaceNet 2}\\
\cmidrule(lr){2-3}\cmidrule(lr){4-5}
RGB & \multicolumn{1}{c}{\shortstack{RBW mIoU\\(\%) $\uparrow$}} & \multicolumn{1}{c}{\shortstack{Height\\RMSE (m) $\downarrow$}} & \multicolumn{1}{c}{\shortstack{RBW mIoU\\(\%) $\uparrow$}} & \multicolumn{1}{c}{\shortstack{Height\\RMSE (m) $\downarrow$}} & \multicolumn{1}{c}{\shortstack{RBW mIoU\\(\%) $\uparrow$}} & \multicolumn{1}{c}{\shortstack{Building IoU\\(\%) $\uparrow$}} & \multicolumn{1}{c}{\shortstack{Building IoU\\(\%) $\uparrow$}}\\
\midrule
Rendered & 61.65 & 7.15 & 66.19 & 11.26 & \textbf{48.08} & 69.17 & 61.24\\
Ours & \textbf{64.74} & \textbf{5.27} & \textbf{67.80} & \textbf{9.09} & 46.66 & \textbf{73.28} & \textbf{64.30}\\
\bottomrule
\end{tabular*}
\end{center}
\end{table}

\FloatBarrier
\subsection{\texorpdfstring{Urban Semantic 3D Reconstruction}{Urban Semantic 3D Reconstruction}}
\label{sec:urban_semantic_3d_reconstruction}
\begin{figure}[!htbp]
\centering
\includegraphics[width=\linewidth]{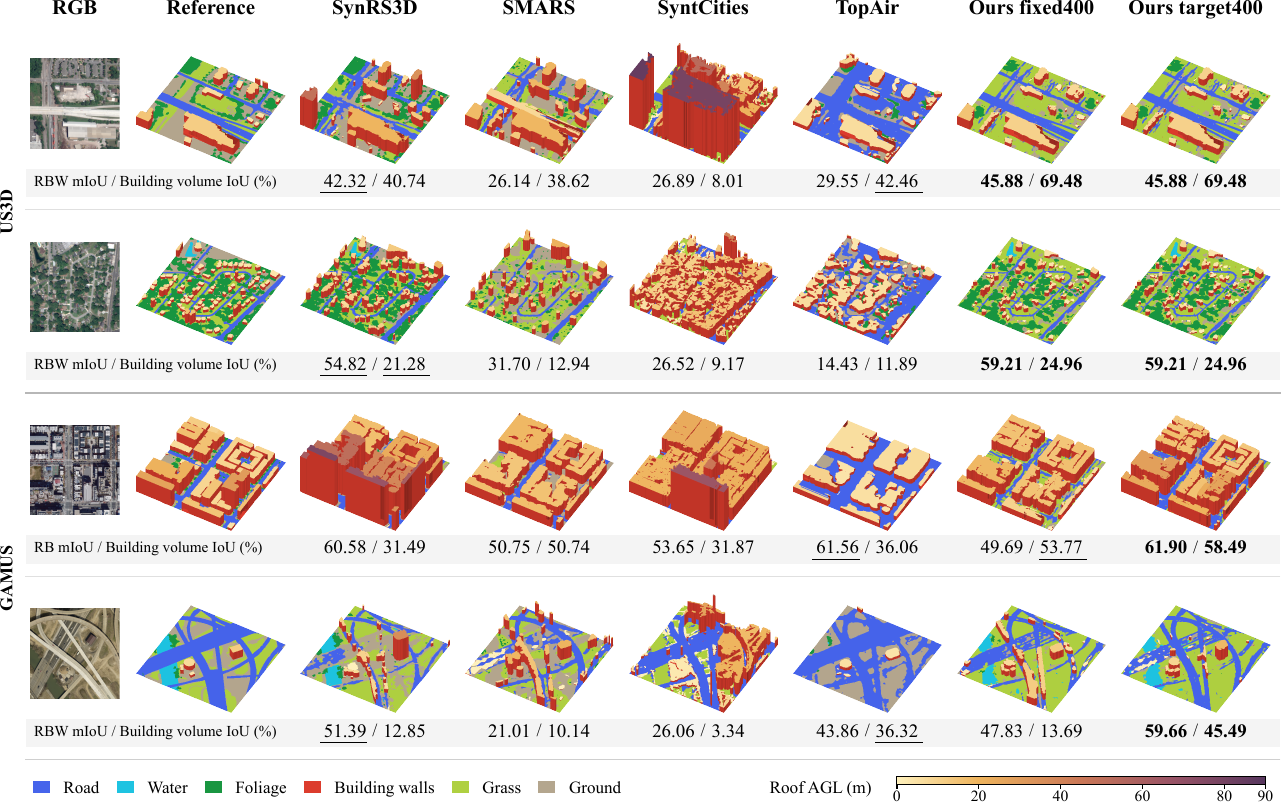}
\caption{Urban semantic 3D reconstruction results on US3D (top) and GAMUS (bottom).}
\label{fig:3d_reconstruction}
\end{figure}

We evaluate the complete pipeline through urban semantic 3D reconstruction from a single satellite image. Following the single-view semantic 3D track of the 2019 IEEE GRSS Data Fusion Contest~\citep{kunwar2021dfc}, the downstream models predict per-pixel semantic labels and above-ground heights to assemble a semantic 3D scene with buildings extruded at LoD1 (Figure~\ref{fig:3d_reconstruction}). Height extrusion is restricted to buildings because extruding vegetation or elevated roads would erroneously fill the open spaces beneath them with solid volumes. Preserving physically valid urban building geometry is critical for applications such as seismic risk assessment, city-scale wind field simulation, and solar access analysis~\citep{biljecki2015applications}. Accordingly, we adopt building volume IoU to jointly evaluate footprint and height accuracy.

We compare our synthetic training data with SynRS3D, SMARS~\citep{fuentesreyes2023smars}, SyntCities~\citep{fuentesreyes2022syntcities}, and TopAir~\citep{alaaeldin2026topair} on US3D and GAMUS, using 400 training images per source. We consider two configurations of our data: \textbf{OSM-Fixed-400} uses a shared training set generated from layouts of Jacksonville and Omaha, the two US3D cities, for evaluation on both datasets; \textbf{OSM-Target-City-400} uses layouts selected according to the target dataset, drawing from Jacksonville and Omaha for US3D, and New York City, Philadelphia, and Washington, D.C. for GAMUS.

\begin{table}[!htb]
\caption{Results of urban semantic 3D reconstruction. Bold: best; underline: second best.}
\label{tab:urban3dreconstruction}\label{tab:lod1_pipeline}
\begin{center}
\small\setlength{\tabcolsep}{3pt}
\begin{tabular*}{\linewidth}{@{\extracolsep{\fill}}lrrrrrr@{}}
\toprule
 & \multicolumn{6}{c}{Building Volume IoU (\%) $\uparrow$}\\
\cmidrule(lr){2-7}
\multirow{2}{*}{Test dataset} & \multicolumn{1}{c}{\multirow{2}{*}{SynRS3D}} & \multicolumn{1}{c}{\multirow{2}{*}{SMARS}} & \multicolumn{1}{c}{\multirow{2}{*}{SyntCities}} & \multicolumn{1}{c}{\multirow{2}{*}{TopAir}} & \multicolumn{2}{c}{Ours}\\
\cmidrule(lr){6-7}
 & & & & & \multicolumn{1}{c}{OSM-Fixed-400} & \multicolumn{1}{c}{OSM-Target-City-400}\\
\midrule
US3D & 26.10 & 24.76 & 8.15 & \underline{30.44} & \textbf{37.09} & \textbf{37.09}\\
GAMUS & 31.91 & 36.23 & 12.72 & 41.40 & \underline{43.71} & \textbf{44.11}\\
\bottomrule
\end{tabular*}
\end{center}
\end{table}

As shown in Table~\ref{tab:urban3dreconstruction}, both configurations of our data surpass all external synthetic sources on US3D and GAMUS. Our pipeline further enables imagery generation from the layouts of specific target cities, allowing the synthetic data to better match local urban structure and spatial distributions. Using target-city layouts, OSM-Target-City-400 retains the same US3D training set while achieving an additional gain on GAMUS, supporting the benefit of tailoring synthetic training data to the target domain.

\FloatBarrier
\subsection{Ablation Study}
\label{sec:d17_ablation}

\textbf{Generator adaptation.} We compare our adapted generator (HDCA + LoRA) with unadapted FLUX.2-dev variants conditioned on a Blender-rendered PBR reference image, a depth ControlNet, or summed semantic and height ControlNets, using the same OSM-Fixed-400 layouts, labels, and downstream training budget. As shown in Table~\ref{tab:d17_ablation_main}, our adapted generator substantially outperforms all unadapted baselines, more than doubling the US3D mIoU while achieving the highest segmentation accuracy across all three datasets and the best building volume IoU on US3D and GAMUS.

\begin{table}[!htb]
\caption{Ablation of generator adaptation. Bold: best.}
\label{tab:d17_ablation_main}\label{tab:osm_flux_baselines}
\begin{center}
\small\setlength{\tabcolsep}{2pt}
\begin{tabular*}{\linewidth}{@{\extracolsep{\fill}}lrrrrrrr@{}}
\toprule
\multirow{2}{*}{Configuration}
& \multicolumn{3}{c}{mIoU (\%) $\uparrow$}
& \multicolumn{2}{c}{\shortstack{Height RMSE (m) $\downarrow$}}
& \multicolumn{2}{c}{\shortstack{Building volume\\IoU (\%) $\uparrow$}}\\
\cmidrule(lr){2-4}\cmidrule(lr){5-6}\cmidrule(l){7-8}
& US3D & GAMUS & LoveDA & US3D & GAMUS & US3D & GAMUS\\
\midrule
FLUX.2 (PBR reference) & 20.20 & 23.27 & 19.83 & \textbf{6.91} & 7.44 & 6.87 & 19.86\\
FLUX.2 + depth ControlNet & 18.35 & 17.53 & 18.27 & 7.19 & 7.78 & 17.75 & 26.32\\
FLUX.2 + S+H ControlNets & 22.25 & 14.90 & 19.29 & 7.16 & 7.78 & 20.40 & 28.37\\
Ours (HDCA + LoRA) & \textbf{49.41} & \textbf{36.06} & \textbf{30.87} & 6.95 & \textbf{7.23} & \textbf{37.09} & \textbf{43.71}\\
\bottomrule
\end{tabular*}
\end{center}
\end{table}

\begingroup
\textbf{Conditioning module.} We further evaluate the conditioning design by replacing HDCA with a semantic-only or a simple semantic-height concatenation adapter trained under identical settings. As shown in Table~\ref{tab:conditioning_design}, although the simpler adapters retain higher 2D semantic agreement, HDCA achieves the strongest height consistency, accurately localizes height edits to target buildings (Figure~\ref{fig:height_edit_arms}), and yields the lowest downstream building-height error. Notably, the conditioning adapter functions as an interchangeable module within our flexible pipeline that can be tailored to specific downstream priorities: we adopt HDCA here to ensure accurate 3D building volume reconstruction, whereas simpler variants can be seamlessly substituted for purely 2D semantic tasks.

\begin{table}[!htb]
\begingroup
\caption{Ablation of the conditioning module. $\rho$: rank correlation of assigned and read building heights; slope ratio relative to real images; downstream RMSE on building pixels. Bold: best.}
\label{tab:conditioning_design}
\begin{center}
\small\setlength{\tabcolsep}{2pt}
\begin{tabular*}{\linewidth}{@{\extracolsep{\fill}}lrrrrrrrr@{}}
\toprule
\multirow{3}{*}{Conditioning} & \multicolumn{2}{c}{Semantic consistency} & \multicolumn{2}{c}{Height consistency} & \multicolumn{4}{c}{Downstream building-height RMSE (m) $\downarrow$}\\
\cmidrule(lr){2-3}\cmidrule(lr){4-5}\cmidrule(l){6-9}
 & \multicolumn{1}{c}{\multirow{2}{*}{\shortstack{mIoU\\(\%) $\uparrow$}}} & \multicolumn{1}{c}{\multirow{2}{*}{\shortstack{BF@2px\\(\%) $\uparrow$}}} & \multicolumn{1}{c}{\multirow{2}{*}{$\rho$ $\uparrow$}} & \multicolumn{1}{c}{\multirow{2}{*}{\shortstack{Slope\\ratio $\uparrow$}}} & \multicolumn{2}{c}{SynRS3D layouts} & \multicolumn{2}{c}{OSM-Fixed-400}\\
\cmidrule(lr){6-7}\cmidrule(l){8-9}
 & & & & & US3D & GAMUS & US3D & GAMUS\\
\midrule
Semantic-only & 63.44 & \textbf{75.97} & 0.102 & 0.51 & 25.37 & 26.61 & 8.27 & 10.38\\
Concatenation & \textbf{64.56} & 72.01 & 0.186 & 0.82 & 17.89 & 20.46 & 8.23 & 10.23\\
HDCA (ours) & 60.43 & 66.71 & \textbf{0.240} & \textbf{0.92} & \textbf{8.05} & \textbf{14.43} & \textbf{7.69} & \textbf{10.12}\\
\bottomrule
\end{tabular*}
\end{center}
\endgroup
\end{table}

\begin{figure}[!htb]
\centering
\includegraphics[width=\linewidth]{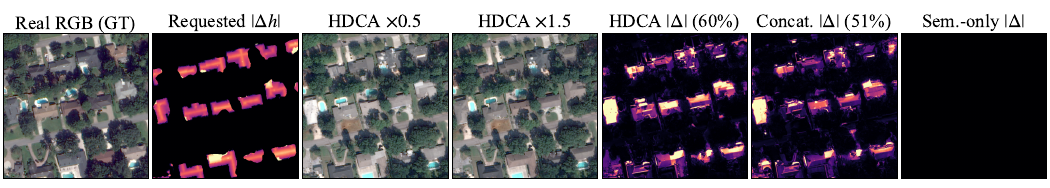}
\caption{Paired height edits ($0.5\times\rightarrow1.5\times$), all else fixed. $|\Delta|$: RGB change ($\times4$) and its share on edited buildings (48-layout mean: HDCA 38.3\%, concatenation 32.9\%).}
\label{fig:height_edit_arms}
\end{figure}
\endgroup

\FloatBarrier
\clearpage
\FloatBarrier
\section{Conclusion}
\label{sec:conclusion}
We presented \method{}, a scalable and controllable pipeline that converts OSM urban layouts into realistic satellite imagery with aligned supervision through 3D scene rendering and diffusion-based RGB generation. HDCA integrates semantic and height conditions to guide imagery synthesis, while configurable scenes enable the construction of diverse, richly annotated datasets. The resulting \dataset{} comprises $20{,}097$ samples across $20$ cities with complementary 2D and 3D annotations for urban perception and reconstruction. Experiments demonstrate improvements in generation quality, label adherence, and downstream performance, with the complete pipeline outperforming the evaluated synthetic training sources in urban semantic 3D reconstruction.\label{end:maintext}

\interlinepenalty=10000
\bibliography{main}
\end{document}